%% file: main.tex
\pdfoutput=1
\documentclass{article}
\usepackage{arxiv}
\usepackage[T1]{fontenc}
\usepackage[utf8]{inputenc}
\usepackage{microtype}
\usepackage{amsmath,amssymb}
\usepackage{booktabs,array,multirow}
\usepackage{graphicx}
\usepackage{xcolor}
\usepackage{tikz}
\definecolor{poolblue}{HTML}{2A78D6}
\definecolor{singleorange}{HTML}{EB6834}
\usepackage[numbers,sort&compress]{natbib}
\usepackage[colorlinks=true,linkcolor=blue!50!black,citecolor=blue!50!black,urlcolor=blue!50!black]{hyperref}
\usepackage[capitalise]{cleveref}
\crefname{figure}{Figure}{Figures}\Crefname{figure}{Figure}{Figures}
\usepackage{orcidlink}
\renewcommand{\undertitle}{A Preprint}
\renewcommand{\headeright}{A Preprint}
\renewcommand{\shorttitle}{Designing Pooled Models for Families of Small Regression Tasks}
\let\cite\citep
\graphicspath{{figures/}}
\newcommand{\ZrO}{ZrO$_2$}

\title{Designing Pooled Models for\\ Families of Small Regression Tasks}
\author{Sarah Grewe\,\orcidlink{0009-0009-7572-826X}\\
  Bochum University of Applied Sciences\\
  \texttt{sarah.grewe@hs-bochum.de}
  \And
  J\"org Frochte\,\orcidlink{0000-0002-5908-5649}\\
  Bochum University of Applied Sciences\\
  \texttt{joerg.frochte@hs-bochum.de}}
\date{}

\begin{document}
\maketitle
\setlength{\headheight}{22.4pt}

\begin{abstract}
For related regression tasks with few experiments each, one can train one single-task model per task or one pooled model that receives a description of the task as input. We argue that the gain of the pooled model is determined by its design. We derive two conditions: the inputs must have the same meaning in every task, and the order that the task encoding carries must be meaningful, as measured descriptors can provide. A counting argument shows that $K$ tasks with $d$ descriptors in general position cannot test even an affine dependence of the response level on the descriptors as long as $K\le d+1$. Splitting the response into shape and level gives expectations for a target task with full, few and no data. We test them on abrasive waterjet milling experiments with four materials, evaluated per task with nested model selection. With full data, pooling costs no significant accuracy. With ten experiments on a titanium alloy, it halves the median error from 19.3 to 9.8\,\%. The encoding decides this: with a reference-coded identifier, which is harmless in linear regression, the gain is lost. For a new metal, the response shape transfers, and five experiments suffice to correct its level.
\end{abstract}


\input{sec_body.tex}

\section*{Acknowledgements}
This work was funded by the Ministry of Economic Affairs of the State of North Rhine-Westphalia (Germany) under grant no.\ EFRE-20800516.

\bibliographystyle{unsrtnat}
\bibliography{../references}
\end{document}

%% file: sec_body.tex
\section{Introduction}
\label{sec:intro}
In many applications of machine learning in engineering and science, the data do not form one large dataset. They form a family of related regression tasks. For example, the same type of machine is operated at different sites, the same sensor is calibrated for different devices, or the same manufacturing process is applied to different materials. Every task has its own response, and every data point is an experiment that costs time and money, so each task has only a small dataset. In this situation there are two ways to set up the model. One can train a \emph{single-task} model for each task on the data of this task alone. Alternatively, one can train one \emph{pooled} model on the data of all tasks, which receives a description of the task as additional input. In forecasting, this choice is known as local versus global modelling~\cite{MonteroManso2021}, and in multilevel statistics as no pooling versus complete pooling~\cite{GelmanHill2007}.

At first sight, the pooled model has the advantage of much more data. However, more data do not automatically mean more information. An experiment on another task tells something about the target task only as far as the responses of the two tasks resemble each other, and only if the model can recognise this resemblance from the description of the tasks. If the description gives the model no usable relation between the tasks, the pooled model can do no better than the single-task models. If it suggests a relation that does not exist, the data of the other tasks distort the prediction, and the pooled model is worse. Simply numbering the tasks, for example, gives the model an order of the tasks that does not exist. The way the tasks are described is therefore the first question for a pooled model. With a good description, pooling should help most for a task with only a few experiments, and it raises the hope of predicting a new task without any experiment.

As a case study we use real experiments in abrasive waterjet milling (AWJM). In this process, a high-pressure water jet loaded with abrasive particles removes material down to a given milling depth. The depth depends on the water pressure, the abrasive mass flow rate and the traverse speed, and this relation differs strongly between materials. Each experiment costs machine time and a profilometer measurement, so the datasets are small, as is typical for materials and manufacturing~\cite{Xu2023,Xie2025}, and published AWJM models such as those of \citet{Prabhu2021}, \citet{Deng2023} and \citet{prabhu2024} are each trained for one material. In our case a task is a material. For three materials, a titanium alloy, a stainless steel and a \ZrO{} ceramic, a full parameter study on the same machine is available ($n=639$). A fourth one, Inconel~718, was milled in only 60 experiments and plays the role of a new material. The contributions of this paper are the following.
\begin{itemize}
\item We derive conditions that the inputs and the description of the tasks have to fulfil in a pooled model. A counting argument shows that what can be learned about this description is limited by the number of tasks, however many data points each task has.
\item We split the response of a task into its shape and its level and obtain from this what to expect of pooling when the target task has a full dataset, a few experiments, or none.
\item We show that one metric over all tasks can reverse the comparison of the two strategies, and we give a protocol that evaluates per task with a nested selection of the models.
\item We test the expectations on the AWJM experiments and find them supported. With ten experiments on the target material, pooling halves the median error from 19.3 to 9.8\,\% or brings no gain, depending on how the tasks are encoded. For a new metal, the shape of the response transfers, and five experiments are enough to correct its level.
\end{itemize}

\section{Related Work}
\label{sec:related}
Whether one model for all tasks can replace one model per task has been examined most thoroughly for time series. \citet{MonteroManso2021} show that a global method, which fits one function to all series, is not more restrictive than local methods, which fit one function to each series, and that global methods perform well even on heterogeneous groups of series. They also point out that this result does not hold for sets of regression problems in general. Two regression tasks can have different responses at the same input, and then no single function of this input can serve both. This is the situation we consider here, since our tasks are observed at the same inputs, and it is the reason why the model needs a description of the task. In multilevel statistics, the two strategies correspond to no pooling and to complete pooling with predictors at the level of the group, and partial pooling lies between them~\cite{GelmanHill2007}. In multi-task learning~\cite{ZhangYang2022}, a source task that is not sufficiently similar can lower the performance on the target, which is known as negative transfer~\cite{Wang2019NegativeTransfer}.

How the tasks are described to the model has received less attention. Closest to our pooled model is the work of \citet{Bonilla2007}, who give every task a vector of task-specific features and train one Gaussian process on the combined data of all tasks. Their later model learns a free covariance between the tasks instead~\cite{Bonilla2008}, which is not available for a task without data. For this model they show that the transfer between tasks cancels if all tasks are observed without noise at the same inputs. \citet{Rostami2020} use descriptions of the tasks to obtain a model for a new task without data, and note that it remains open what makes a description effective. In manufacturing, materials have been described by thermomechanical properties in a model of milling forces~\cite{EbrahimiAraghizad2024}, and one roughness model has been built for three materials~\cite{Bennett2024MultiMaterial}. AWJM models are fitted per material~\cite{Grewe2026}. These models rest on the idea that tasks with similar descriptions have similar responses. We ask what a description has to fulfil for this to hold, and how much can be learned about it from a given number of tasks.

The evaluation is a topic of its own. A pooled model is easily evaluated with one metric over all tasks, as for example in \citet{Akbari2022MeltpoolNet}. That an average can hide a failure on a part of the data is known from other fields, for example as hidden stratification in medical imaging~\cite{OakdenRayner2020}. With small samples, performance estimates have large error bars~\cite{Varoquaux2018}, and tuning on the evaluation data biases a comparison~\cite{Cawley2010}. We therefore use nested and repeated cross-validation, the corrected resampled $t$-test~\cite{Nadeau2003,Bouckaert2004} and its Bayesian counterpart~\cite{Corani2015,Benavoli2017}. For the prediction on a new domain, \citet{Gulrajani2021} argue that the criterion of model selection is part of the method and consider, among others, the selection by leaving out one training domain. We meet the same question when a pooled model is transferred to a new task.

\section{Designing a Pooled Model}
\label{sec:design}
\input{sec_design}

\section{Case Study}
\label{sec:data}
\input{sec_data}

\section{Evaluation Protocol}
\label{sec:method}
\input{sec_method}

\section{Results}
\label{sec:results}
\input{sec_results}

\section{Discussion and Conclusion}
\label{sec:discussion}
\input{sec_discussion}

%% file: sec_design.tex
In this section we derive what the inputs and the description of the tasks have to fulfil so that a pooled model can gain from the data of other tasks, and where its limit lies. The result consists of two conditions on the design, a limit that we call the counting limit, and three expectations that the experiments in the later sections put to the test.

We consider a number of $K$ related regression tasks, which we index by $k=1,\dots,K$. All tasks have the same inputs $x\in\mathcal X$. Task $k$ has an unknown response $f_k:\mathcal X\to\mathbb R$ and a small dataset of $n_k$ experiments. A \emph{single-task} model is trained on the data of one task alone. A \emph{pooled} model is one function $g:\mathcal X\times\mathbb R^d\to\mathbb R$. It is trained on the union of all datasets, in which every experiment of task $k$ is extended by an encoding $z_k\in\mathbb R^d$ of this task, and $g(x,z_k)$ is its prediction for task $k$.

\begin{figure}[t]
\centering
\resizebox{0.62\textwidth}{!}{%
\begin{tikzpicture}[font=\footnotesize, >=stealth,
  note/.style={font=\scriptsize, text=black!75, align=center}]
  \newcommand{\taskplane}[2]{\draw[#2] (#1,0) -- (#1+0.9,0.65) -- (#1+0.9,2.55) -- (#1,1.9) -- cycle;}
  \newcommand{\pts}[3]{\foreach \a/\b in {#3} \fill[#2] (#1+0.9*\a,0.65*\a+1.9*\b) circle (1.15pt);}
  \draw[->, black!55] (0,-0.35) -- (7.1,-0.35);
  \node[note, anchor=north] at (4.25,-0.38) {task encoding $z$};
  \draw[->, black!55] (0,-0.35) -- (0,2.2);
  \node[note, rotate=90, anchor=south] at (-0.02,0.95) {inputs $x$};
  \taskplane{5.7}{draw=poolblue, fill=poolblue!10}
  \pts{5.7}{poolblue}{0.15/0.2,0.4/0.12,0.75/0.18,0.2/0.45,0.55/0.4,0.85/0.5,0.12/0.72,0.45/0.7,0.7/0.8,0.9/0.85,0.3/0.9,0.6/0.6}
  \taskplane{0.45}{draw=poolblue, fill=poolblue!10}
  \pts{0.45}{poolblue}{0.15/0.2,0.4/0.12,0.75/0.18,0.2/0.45,0.55/0.4,0.85/0.5,0.12/0.72,0.45/0.7,0.7/0.8,0.9/0.85,0.3/0.9,0.6/0.6}
  \taskplane{2.75}{draw=poolblue, fill=poolblue!10}
  \pts{2.75}{poolblue}{0.15/0.2,0.4/0.12,0.75/0.18,0.2/0.45,0.55/0.4,0.85/0.5,0.12/0.72,0.45/0.7,0.7/0.8,0.9/0.85,0.3/0.9,0.6/0.6}
  \taskplane{1.6}{draw=black!70, densely dashed, fill=white}
  \pts{1.6}{black!80}{0.25/0.25,0.7/0.6,0.4/0.85}
  \draw[->, poolblue, line width=0.9pt] (1.4,1.25) -- (1.62,1.25);
  \draw[->, poolblue, line width=0.9pt] (2.73,1.25) -- (2.52,1.25);
  \draw[->, poolblue!55, line width=0.4pt, densely dotted] (5.68,1.25) -- (3.75,1.25);
  \node[note] at (4.72,1.45) {little};
  \node[note, anchor=base] at (0.9,2.72) {task 1};
  \node[note, anchor=base] at (2.05,2.72) {target};
  \node[note, anchor=base] at (3.2,2.72) {task 2};
  \node[note, anchor=base] at (6.15,2.72) {task 3};
  \foreach \x/\l in {0.45/z_1,1.6/z_t,2.75/z_2,5.7/z_3} {\draw[black!55] (\x,-0.3) -- (\x,-0.4); \node[note, anchor=north] at (\x,-0.38) {$\l$};}
\end{tikzpicture}}
\caption{The data of a pooled model in the enlarged input space, drawn for $d=1$. All experiments of a task have the same encoding $z_k$ and differ only in $x$. Experiments of other tasks support a prediction for the target task, which has few experiments of its own, to the degree that their encodings are close and that closeness means a similar response.}
\label{fig:subspaces}
\end{figure}
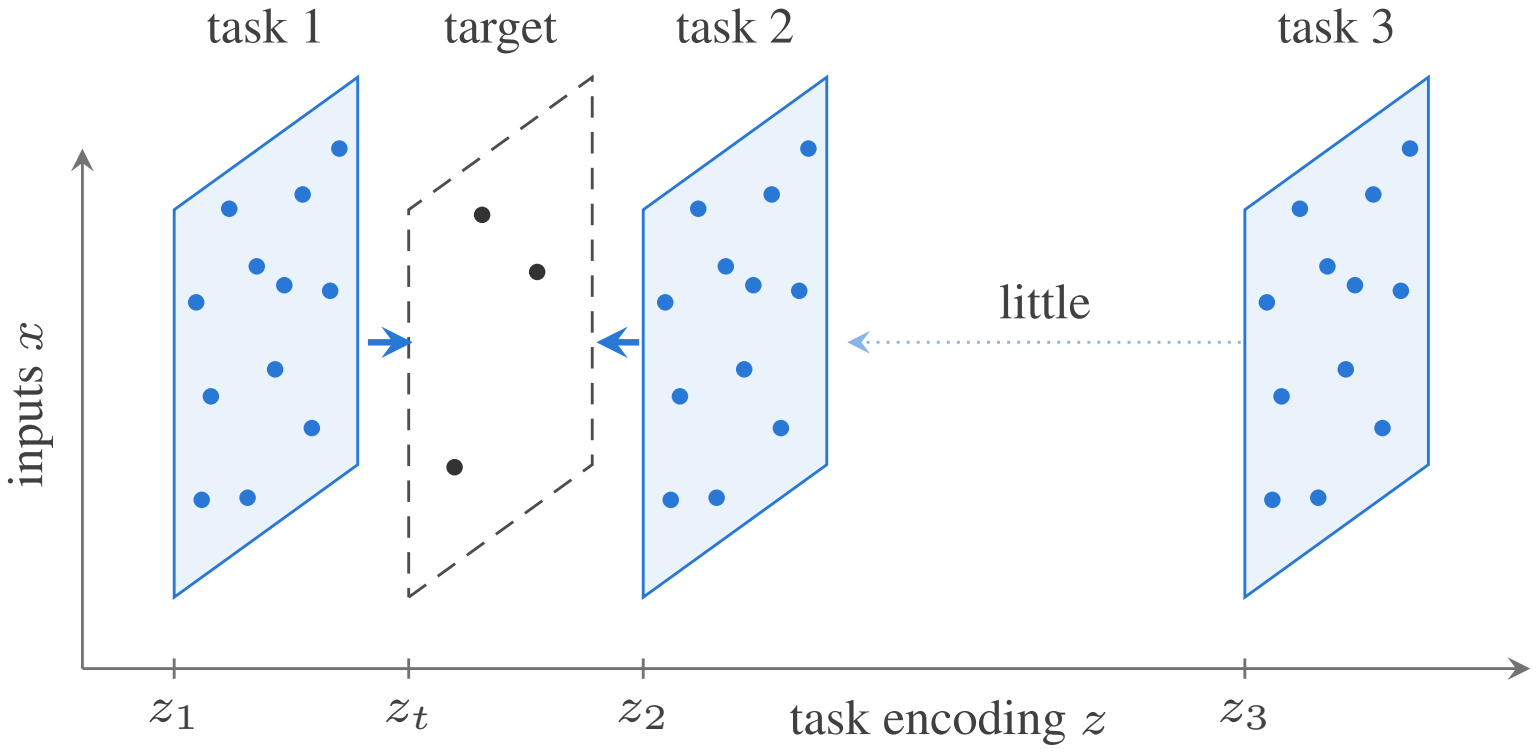

The pooled model has $N=\sum_k n_k$ experiments and thus more than any single-task model, but this alone is no advantage. Our starting point is the geometry of these data. They do not fill the enlarged input space $\mathcal X\times\mathbb R^d$. All experiments of task $k$ lie in the set $\mathcal X\times\{z_k\}$, in which only $x$ varies. \Cref{fig:subspaces} shows these $K$ sets for $d=1$. A prediction for task $k$ is a value of the function $g(\cdot,z_k)$, whereas the experiments of another task $j$ only determine values of $g(\cdot,z_j)$. They support the prediction for task $k$ only through a relation between $g(\cdot,z_j)$ and $g(\cdot,z_k)$ that the learner assumes, for example that the two functions differ little if $z_j$ and $z_k$ are close. If the learner assumes no such relation, the $K$ functions $g(\cdot,z_k)$ can be chosen independently of each other. The fit then separates into $K$ fits, and the pooled model is equivalent to the single-task models. We conclude that the gain of pooling comes entirely from the assumed relation between the tasks, and so does its risk. If $g(\cdot,z_j)$ and $g(\cdot,z_k)$ are tied to each other although $f_j$ and $f_k$ differ, the data of task $j$ distort the prediction for task $k$.

For pooling to help a task $k$, three things are therefore needed. There have to be tasks $j$ whose responses $f_j$ resemble $f_k$. The encoding must not hide this resemblance: where it carries distances, the response has to change gradually with $z$, so that tasks with nearby encodings have similar responses. Finally, the learner has to be flexible enough to keep the differences that remain between the tasks. The first is a property of the application and the third a property of the learner. The second is a matter of design, and from it we obtain the two conditions for a pooled model of this form.

The first condition concerns the inputs. A single-task model is free in its choice of features, because it only has to describe one task. In the pooled model, experiments of different tasks can be compared only if every component of $x$ denotes the same quantity in every task. Features that were engineered for one task and have no meaning for another one are therefore not admissible.

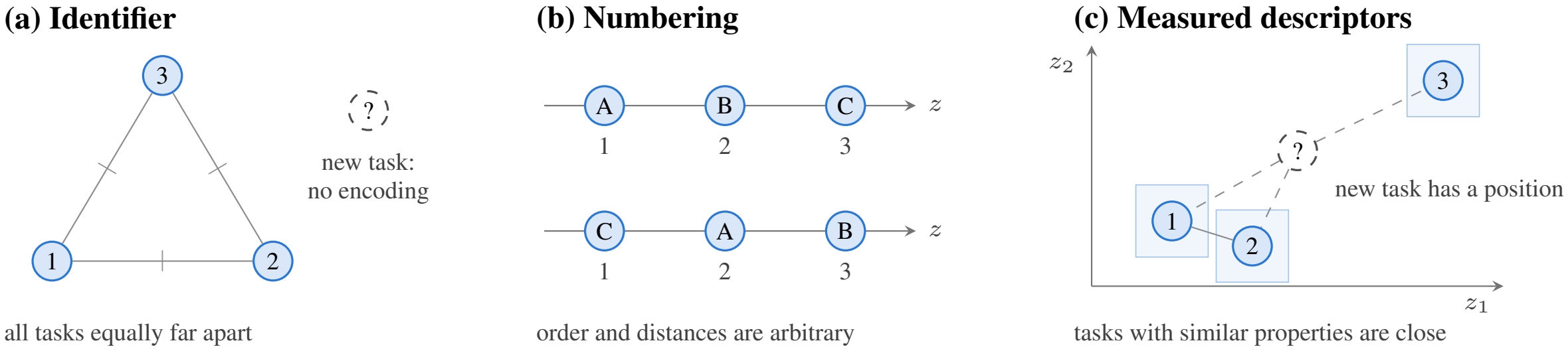
\begin{figure}[t]
\centering
\begin{tikzpicture}[font=\footnotesize, >=stealth,
  task/.style={circle, draw=poolblue, fill=poolblue!18, line width=0.6pt, inner sep=0pt, minimum size=11pt},
  newtask/.style={circle, draw=black!70, dashed, line width=0.6pt, inner sep=0pt, minimum size=11pt},
  ttl/.style={font=\footnotesize\bfseries, anchor=west},
  note/.style={font=\scriptsize, text=black!75, align=left}]
\begin{scope}
  \node[ttl] at (-0.3,2.75) {(a) Identifier};
  \node[task] (a1) at (0.3,0.35) {\scriptsize 1};
  \node[task] (a2) at (2.5,0.35) {\scriptsize 2};
  \node[task] (a3) at (1.4,2.2) {\scriptsize 3};
  \foreach \u/\v in {a1/a2,a2/a3,a3/a1} \draw[black!45] (\u) -- node[sloped, inner sep=0pt] {\tiny$|$} (\v);
  \node[newtask] (an) at (3.45,1.85) {\scriptsize ?};
  \node[note, anchor=north, align=center] at (3.45,1.55) {new task:\\no encoding};
  \node[note, anchor=north west] at (-0.3,-0.15) {all tasks equally far apart};
\end{scope}
\begin{scope}[xshift=5.3cm]
  \node[ttl] at (-0.3,2.75) {(b) Numbering};
  \draw[->, black!55] (-0.1,1.9) -- (3.6,1.9) node[right, note] {$z$};
  \node[task] (b1) at (0.5,1.9) {\scriptsize A};
  \node[task] (b2) at (1.7,1.9) {\scriptsize B};
  \node[task] (b3) at (2.9,1.9) {\scriptsize C};
  \foreach \x/\l in {0.5/1,1.7/2,2.9/3} \node[note] at (\x,1.5) {\l};
  \draw[->, black!55] (-0.1,0.65) -- (3.6,0.65) node[right, note] {$z$};
  \node[task] (c1) at (0.5,0.65) {\scriptsize C};
  \node[task] (c2) at (1.7,0.65) {\scriptsize A};
  \node[task] (c3) at (2.9,0.65) {\scriptsize B};
  \foreach \x/\l in {0.5/1,1.7/2,2.9/3} \node[note] at (\x,0.25) {\l};
  \node[note, anchor=north west] at (-0.3,-0.15) {order and distances are arbitrary};
\end{scope}
\begin{scope}[xshift=10.65cm]
  \node[ttl] at (-0.3,2.75) {(c) Measured descriptors};
  \draw[->, black!55] (0,0.1) -- (4.1,0.1) node[below left, note] {$z_1$};
  \draw[->, black!55] (0,0.1) -- (0,2.5) node[below left, note, xshift=-1pt] {$z_2$};
  \foreach \x/\y in {0.8/0.75,1.6/0.5,3.5/2.15} \filldraw[fill=poolblue!7, draw=poolblue!45, line width=0.3pt] (\x-0.36,\y-0.36) rectangle (\x+0.36,\y+0.36);
  \node[task] (d1) at (0.8,0.75) {\scriptsize 1};
  \node[task] (d2) at (1.6,0.5) {\scriptsize 2};
  \node[task] (d3) at (3.5,2.15) {\scriptsize 3};
  \node[newtask] (dn) at (2.05,1.45) {\scriptsize ?};
  \draw[black!45] (d1) -- (d2);
  \draw[black!45, dashed] (dn) -- (d1);
  \draw[black!45, dashed] (dn) -- (d2);
  \draw[black!45, dashed] (dn) -- (d3);
  \node[note, anchor=west] at (2.3,1.05) {new task has a position};
  \node[note, anchor=north west] at (-0.3,-0.15) {tasks with similar properties are close};
\end{scope}
\end{tikzpicture}
\caption{Three ways to tell a pooled model which task a data point belongs to. (a)~Indicator columns separate the tasks, but all tasks are equally far apart, and a new task has no encoding. (b)~A numbering puts the tasks on a scale whose order depends on the arbitrary assignment. (c)~Measured descriptors place tasks with similar properties close to each other and exist for a new task before its first experiment. Shaded boxes mark their spread: tasks 1 and 2 differ by more than the spread in $z_1$ but not in $z_2$.}
\label{fig:encoding}
\end{figure}

The second condition concerns the encoding. The encoding has to separate the tasks, that is $z_j\neq z_k$ whenever $f_j\neq f_k$, because a single function cannot return different outputs for the same input~\cite{MonteroManso2021}. We argue that separation is not enough. Whatever order and distances the encoding carries have to be meaningful, and only a meaningful order gives a new task a position. Models with task features assume such an order implicitly~\cite{Bonilla2007,Rostami2020}, and we make it a condition on the design. The simplest encoding that separates the tasks is an identifier with one indicator column per task, and \cref{fig:encoding} illustrates what it lacks. With indicator columns, all tasks have the same distance to each other. The encoding then gives the learner no prior information about which tasks are more similar than others. Such a similarity has to be learned from the responses. In addition, a task that was not part of the training data has no indicator column, so nothing places a new task among the known ones. Numbering the tasks does not help. The order of the tasks and the distances between them then depend only on the arbitrary assignment of the numbers, and a different assignment gives a different model.

To carry a meaningful order and to give a new task a position, the encoding $z_k$ has to consist of $d$ properties that are measured on the task itself, each of them with at least a meaningful order. We call such properties \emph{descriptors}. In our case they are properties of the material. With descriptors, a new task has a position $z_\text{new}$ among the known ones before its first experiment, and tasks with similar properties lie close to each other. Whether a small distance then also means similar responses cannot be guaranteed by the encoding alone. It is plausible if the descriptors are related to the mechanism behind the response. How much of this structure is used depends on the learner. Tree ensembles split an input at thresholds. A split on a descriptor can separate the tasks only along the order of its $K$ values, so trees use this order and not the distances. Gaussian processes with the usual stationary kernels use the distances between the $z_k$. In practice, the choice of descriptors is narrow. A descriptor has to be defined for every task and measured in the same way for every task. In materials science, this already excludes many candidates, because a property is often determined by different methods for different classes of materials. A descriptor is also known only up to a spread, because its value varies within one nominal material. Its order is meaningful only between tasks that differ by more than this spread. Where they do not, their order is as arbitrary as in a numbering.

\begin{figure}[t]
\centering
\resizebox{0.62\textwidth}{!}{%
\begin{tikzpicture}[font=\footnotesize, >=stealth,
  note/.style={font=\scriptsize, text=black!75, align=left},
  src/.style={circle, draw=poolblue, fill=poolblue!18, line width=0.6pt, inner sep=0pt, minimum size=5pt},
  new/.style={circle, draw=black!70, densely dashed, line width=0.5pt, inner sep=0pt, minimum size=5pt, fill=white}]
\begin{scope}
  \draw[->, black!55] (0,0) -- (3.2,0);
  \draw[->, black!55] (0,0) -- (0,3.0);
  \node[note, anchor=north] at (1.6,-0.02) {input $x$};
  \node[note, rotate=90, anchor=south] at (-0.05,1.5) {response};
  \draw[poolblue, line width=0.9pt] plot[smooth] coordinates {(0.25,2.75) (0.9,2.3) (1.6,2.05) (2.3,1.9) (2.8,1.83)};
  \draw[poolblue, line width=0.9pt] plot[smooth] coordinates {(0.25,1.0) (0.9,0.55) (1.6,0.3) (2.3,0.15) (2.8,0.08)};
  \draw[black!70, dashed, line width=0.9pt] plot[smooth] coordinates {(0.25,1.75) (0.9,1.3) (1.6,1.05) (2.3,0.9) (2.8,0.83)};
  \draw[<->, black!70] (2.95,1.2) -- (2.95,0.46);
  \node[note, anchor=west] at (2.95,0.83) {?};
  \node[note, anchor=north west] at (-0.1,-0.42) {shape: shared, learned\\from all experiments};
\end{scope}
\begin{scope}[xshift=4.05cm]
  \draw[->, black!55] (0,0) -- (3.2,0);
  \draw[->, black!55] (0,0) -- (0,3.0);
  \node[note, anchor=north] at (1.3,-0.02) {descriptor $z$};
  \node[note, rotate=90, anchor=south] at (-0.05,1.5) {level $c$};
  \draw[black!35, densely dotted] (2.85,0) -- (2.85,2.95);
  \node[note, anchor=north] at (2.85,-0.02) {$z_\text{new}$};
  \draw[poolblue!70, line width=0.7pt] (0.6,1.9) -- (2.85,0.47);
  \draw[poolblue!70, line width=0.7pt] plot[smooth] coordinates {(0.6,1.9) (1.15,1.45) (1.7,1.2) (2.3,1.5) (2.85,2.4)};
  \draw[poolblue!70, line width=0.7pt] plot[smooth] coordinates {(0.6,1.9) (1.15,1.62) (1.7,1.2) (2.3,1.22) (2.85,1.45)};
  \foreach \x/\y in {0.6/1.9,1.7/1.2} \node[src] at (\x,\y) {};
  \foreach \y in {2.4,1.45,0.47} \node[new] at (2.85,\y) {};
  \node[note, anchor=north west] at (-0.1,-0.42) {level: only $K$ observations,\\open at a new task};
\end{scope}
\end{tikzpicture}}
\caption{What a pooled model can learn, drawn for one descriptor and $K=2$ tasks, at the counting limit. Left: related tasks have a similar shape, which the experiments of all tasks support. The level of a new task (dashed) is unknown. Right: the level is observed at only $K$ points. A straight line passes through them, and so do many other functions, which differ at the new task.}
\label{fig:shapelevel}
\end{figure}
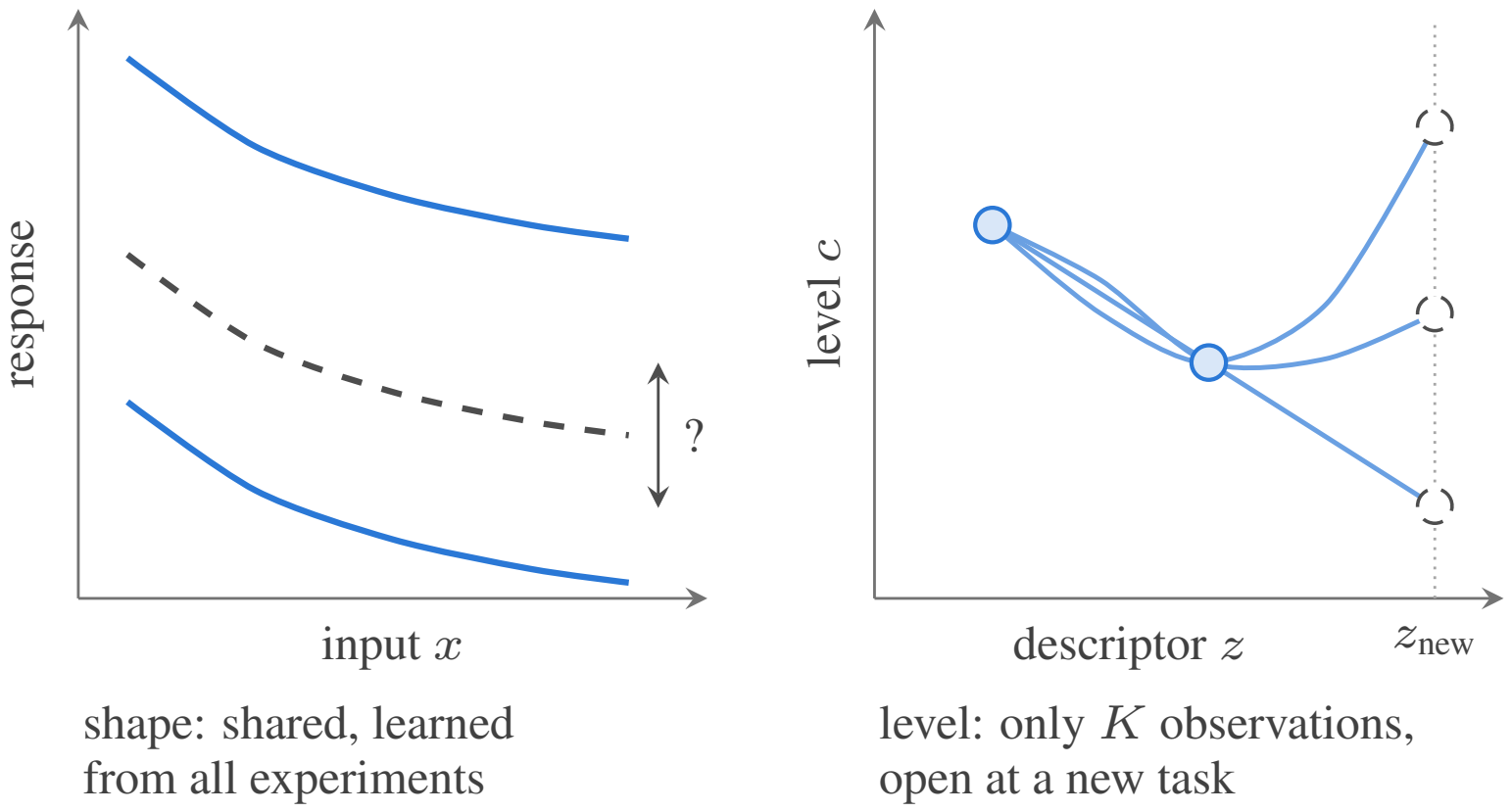

Descriptors remove the shortcomings of an identifier, but they meet a limit of their own. In the direction of $x$, the pooled model has $N$ experiments, of which those of similar tasks add to those of the target task. In the direction of $z$, it has only the $K$ values $z_1,\dots,z_K$, however large the $n_k$ are, because a descriptor is constant within a task. To see what this means, we split the response of a task into two parts,
\begin{equation}\label{eq:shapelevel}
  f_k(x)=c_k+s_k(x),
\end{equation}
where the constant $c_k$ is the mean of $f_k$ over the inputs of interest. We call $c_k$ the \emph{level} and $s_k$ the \emph{shape} of task $k$. In a linear multilevel model, the level corresponds to a varying intercept~\cite{GelmanHill2007}. If $f_k$ is the logarithm of a positive quantity, as in our case study, the level is a multiplicative factor on this quantity. \Cref{fig:shapelevel} illustrates the two parts. For related tasks the shapes $s_k$ are similar, and the pooled model can learn them from all $N$ experiments. The levels are different. The pooled model has to represent them by a function $c:\mathbb R^d\to\mathbb R$ with $c(z_k)=c_k$ for $k=1,\dots,K$, and these are only $K$ conditions. An affine function of $z$ has $d+1$ free parameters. If $K\le d+1$ and the points $z_1,\dots,z_K$ are affinely independent, it fulfils the $K$ conditions exactly for any levels $c_1,\dots,c_K$. We call the result of this counting argument, $K\le d+1$, the \emph{counting limit}. At or below it, already an affine dependence of the level on the descriptors fits the observed levels exactly, whatever they are, so the data cannot test it. The level $c(z_\text{new})$ of a new task then rests on an assumption that the data cannot check. Adding descriptors does not lift this limit, since $K$ points lie in an affine subspace of dimension at most $K-1$. For the design this means that one needs few descriptors that give the tasks a good structure, and that only more tasks can tell how the level depends on them.

\begin{table}[t]
\caption{Expectations for a target task with $n_t$ experiments.}
\label{tab:expectations}
\centering\footnotesize
\begin{tabular}{@{}>{\raggedright\arraybackslash}p{1.25cm}>{\raggedright\arraybackslash}p{2.4cm}>{\raggedright\arraybackslash}p{2.85cm}@{}}
\toprule
Target data & Expectation & Reason \\
\midrule
full dataset & no loss, also on a dissimilar task, and little gain & the encoding separates the tasks, and the target data suffice on their own \\
\addlinespace
few, $n_t$ small & gain, largest for a task with a similar one & shape from the similar tasks, target data mainly for the level \\
\addlinespace
none, $n_t=0$ & shape transfers from a similar task, level cannot be validated & shape as above, level subject to the counting limit $K\le d+1$ \\
\bottomrule
\end{tabular}
\end{table}

From the two conditions, the split into shape and level and the counting limit, we obtain three expectations for a target task $t$ with $n_t$ experiments, which \cref{tab:expectations} summarises. With a full dataset for every task, a sufficiently flexible pooled model can represent every response, so pooling should cost no accuracy, also on a task whose shape differs from the others. A large gain is not to be expected either. For multi-task Gaussian processes it is known that the transfer between tasks cancels if all tasks are observed without noise at the same inputs~\cite{Bonilla2008}. With a small $n_t$, a single-task model has to learn both $c_t$ and $s_t$ from the $n_t$ experiments, whereas the pooled model can take $s_t$ largely from similar tasks and needs the $n_t$ experiments mainly for $c_t$. With $n_t=0$, the zero-shot case, the shape should still transfer from similar tasks, but the level is given by $c(z_t)$ and is therefore subject to the counting limit. In our study, the descriptors are two material properties and each transfer uses three source tasks, so $d=2$ and $K=d+1$.

%% file: sec_data.tex
In AWJM, the inputs are three process parameters, the water pressure~$p$, the abrasive mass flow rate~$\dot m$ and the traverse speed~$v$, so $x=(p,\dot m,v)$. The response is the mean milling depth $\bar d$ of the milled track. Models of abrasive waterjet cutting describe the depth approximately by a power law in the process parameters~\cite{Hashish1984,Hlavac2021}, and we therefore model $y=\log|\bar d|$. With the split of \cref{eq:shapelevel}, the depth of material $k$ is $|\bar d|=e^{c_k}e^{s_k(x)}$, so the level is a factor on the depth and the shape its dependence on the process parameters. All experiments were carried out on the same machine. The titanium alloy, the stainless steel (V2A) and the \ZrO{} ceramic were milled on a common grid of 225 settings, of which 18 are missing for the steel and the ceramic, and Inconel~718 on a coarser grid of 60 settings. \Cref{tab:data} lists the four tasks.

\begin{table}[t]
\caption{The four tasks. $E$: Young's modulus, $H$: Vickers hardness, $|\bar d|$: median depth. Inconel~718: transfer only.}
\label{tab:data}
\centering\footnotesize
\begin{tabular}{@{}lrrrr@{}}
\toprule
Material & $n$ & $E$ [GPa] & $H$ [HV] & $|\bar d|$ [\textmu m] \\
\midrule
Titanium alloy   & 225 & 114.5 & 327.5  & 159 \\
Stainless steel  & 207 & 200.0 & 227.5  & 123 \\
\ZrO{} ceramic   & 207 & 215.0 & 1225.0 & 14 \\
\midrule
Inconel 718      & 60  & 200.0 & 377.5  & 88 \\
\bottomrule
\end{tabular}
\end{table}

The tasks are related, but to a different degree. At identical settings, the log depths of the two metals are almost perfectly correlated (Pearson $r=0.986$), so their shapes nearly coincide. The ceramic is still strongly correlated with the metals ($r=0.89$--$0.92$), but its depth depends less on the pressure and more on the abrasive flow. In the level, the differences are large. The ceramic is milled about ten times less deeply than the metals. Inconel~718 has the shape of the other metals ($r=0.98$ with both), but at identical settings only half the depth of the titanium alloy and 0.60 times that of the steel. The case study therefore contains two similar tasks, one task with a different shape, and a new task with a familiar shape and an unknown level.

The design of \cref{sec:design} is carried out as follows. The inputs of the pooled model are the three process parameters and features derived from them, such as ratios and logarithms, which have the same meaning for every material. For the description of the materials, our industrial partner provided six material properties. With three materials, at most two of them can carry independent information, and already with two the pooled model is at the counting limit of \cref{sec:design}. We use Young's modulus~$E$ and Vickers hardness~$H$ as descriptors, so the encoding of material $k$ is $z_k=(E_k,H_k)$ with $d=2$. Both are defined and measured in the same way for metals and ceramics, both describe how a material resists deformation, and they are also known for Inconel~718. Against the spread of these properties, $E$ separates the titanium alloy from the other three materials and $H$ separates the ceramic from the metals, so the two descriptors complement each other.
A random-forest permutation importance over all candidate inputs agrees with this choice, since $E$ and $H$ are the two most important inputs overall, and the same rule selects the process features. Repeated inside each training set of the experiments, the same rule selects $E$ and $H$ every time. For the pooled model it gives the three process parameters and five features derived from them, which we denote by $\psi(x)$, so the pooled model has the ten inputs $(\psi(x),E,H)$. For the single-task models, which cannot use $E$ and $H$, the rule is applied per material and gives eight to eleven process features. As we will see in \cref{sec:results}, the results do not change when the single-task models receive other input sets.

We use four learners. These are the tree ensembles ExtraTrees (ET), CatBoost (CB)~\cite{Prokhorenkova2018} and Natural Gradient Boosting (NGB)~\cite{Duan2020}, and Gaussian process regression (GPR) as a kernel method that provides a predictive uncertainty. It uses a radial basis function or Mat\'ern kernel with one length scale per input and a white-noise term. The models predict $y=\log|\bar d|$, and all errors are reported on the depth itself after the back-transformation.

Each learner is used in two modes. In the standalone mode (SA) it learns $y$ directly. In the hybrid mode it learns only the residual of a compact physics model, which we call the backbone. As in \citet{Grewe2026}, the backbone is a power law in the process parameters with a pressure term in the denominator based on \citet{Hlavac2021},
\begin{equation}\label{eq:pgh}
  \begin{split}
  \log|\bar d| ={}& \log C + \tfrac32\log p + \gamma\log\dot m\\
  &- \log v - \log(Ap+B),
  \end{split}
\end{equation}
and we refer to it as PG-H(4). Its parameters $C,A,B,\gamma$ are fitted on the training set by robust nonlinear least squares. Only three of them are identifiable, since $C$, $A$ and $B$ enter through $C/B$ and $A/B$, but this does not affect the fitted curve. Fitted alone on all data of a material, it reaches an error of about 15 to 20\,\% and is also the physics baseline that a learned model has to beat. In the single-task models the backbone is fitted per material, and in the pooled model one backbone is fitted on all data. With four learners and two modes, each strategy has eight configurations.

%% file: sec_method.tex
The comparison is built so that the two strategies differ only in the training data and in the inputs described in \cref{sec:data}. Both use the same learners, the same search spaces and the same tuning budget. Hyperparameters are tuned with Optuna~\cite{optuna2019} in a five-fold inner cross-validation on the training data of each outer split only, and features are standardised with training statistics. Two elements of the protocol carry over to other comparisons of this kind: every result is reported per task, and the configuration of each strategy is selected inside the training data.

The experiments follow the three situations of \cref{sec:design}. In the first one, every material has its full dataset. We use a five times repeated five-fold cross-validation over all data, stratified by material and pressure level, which gives 25 outer folds. In each fold, the pooled model is trained on all training points and each single-task model on those of its material, and both are evaluated on the same test points. In the second situation, the target material has only a few experiments. For each target material, 25\,\% of its points are held out as test set. From the rest, nested subsets of $n_t\in\{10,20,40,80\}$ points and the whole rest (all) are drawn, stratified by pressure. The single-task model is trained on these $n_t$ points, and the pooled model on the same points together with all data of the two other materials. This is repeated ten times with different test sets.

In the third situation, the target material has no experiments at all. Each of the four materials, including Inconel~718, is held out in turn, and a pooled model is trained on the three other materials, which we call the source materials. The inputs, the configuration and the hyperparameters are chosen on the source materials alone. For this purpose the inputs are selected again in every fold from the process features, $E$ and $H$ by the rule of \cref{sec:data}. We call the resulting model the zero-shot model. As references we train single-task models and fit PG-H(4) on $n_t\in\{5,10,20,\text{all}\}$ points of the held-out material and evaluate everything on the same ten test sets. Two further models make use of the sources. In the first one, the zero-shot model is kept and only one offset on the log scale is estimated on the $n_t$ target points. In the terms of \cref{sec:design}, this corrects the level and leaves the shape untouched. The second one is the Gaussian process of the source material that is nearest to the target in $(E,H)$, applied without any change.

\begin{table}[t]
\caption{Full data: depth MAPE (\%) per material, mean over 25 outer folds, and probability $P_\text{ROPE}$ that the difference lies within $\pm1$\,pp. Lower MAPE of each pair underlined; $^{*}$/$^{**}$: $p<0.05$/$p<0.01$, corrected resampled $t$-test. Last row: configuration selected in each outer split by its inner cross-validation error.}
\label{tab:e1}
\centering\footnotesize%
\setlength{\tabcolsep}{4pt}
\begin{tabular}{llrrrrrrrrr}
\toprule
 & & \multicolumn{3}{c}{Titanium} & \multicolumn{3}{c}{Stainless steel} & \multicolumn{3}{c}{\ZrO{}}\\
\cmidrule(lr){3-5}\cmidrule(lr){6-8}\cmidrule(lr){9-11}
Model & Mode & single-task & pooled & $P_\text{ROPE}$ & single-task & pooled & $P_\text{ROPE}$ & single-task & pooled & $P_\text{ROPE}$ \\
\midrule
\input{table2}\end{tabular}
\end{table}

A practitioner would use the best configuration of a strategy and would have to find it without the test data. In every outer split we therefore select, for each strategy, the configuration with the lowest inner cross-validation error among its eight configurations and evaluate only this one on the test points. To keep the selection nested, the backbone of the hybrid models is fitted again on the training part of each inner fold. This nested comparison is our main analysis, and the comparisons of individual configurations add to it. For the pooled model, the inner error is computed over all materials. For the zero-shot model, the usual selection by cross-validation over the pooled source data does not test what is wanted, namely the prediction of an unseen material. After the first results we therefore added a second selection, which leaves out one source material at a time and which we abbreviate as LOSO.

The primary metric is the mean absolute percentage error (MAPE) of the depth, computed for each material separately. It is comparable across materials whose depths differ by an order of magnitude, and the root mean squared error of $y$ leads to the same conclusions. With full data, we report the mean difference between pooled and single-task model with its 95\,\% confidence interval (CI) from the corrected resampled $t$-test~\cite{Nadeau2003,Bouckaert2004}. A difference that is not significant does not yet show that two models are equivalent. We therefore also report the posterior probability $P_\text{ROPE}$ of the Bayesian correlated $t$-test~\cite{Corani2015,Benavoli2017} that the difference lies within a region of practical equivalence of $\pm1$ percentage point (pp). This margin is small compared with the variation of the depth within one milled track, whose median coefficient of variation is 5.4 to 9.3\,\% for the three materials of this comparison. As in \citet{Benavoli2017}, two models are called practically equivalent if $P_\text{ROPE}\ge0.95$. With few and with no target data, we report the Hodges-Lehmann estimate of the paired difference over the ten repetitions with its CI from the Wilcoxon signed-rank test as the main test, and for the few-data comparison the corrected resampled $t$-test as a check on the overlap of the repetitions. Holm's correction covers the main comparisons, which are pooled against single-task model at ten and twenty target points for each of the three materials. All further analyses were added after these main comparisons, and their tests are reported without correction.

%% file: table2.tex
ET & SA & 11.13 & \underline{9.37} & 0.24 & 9.41 & \underline{8.40} & 0.44 & \underline{11.78} & 13.06 & 0.35 \\
CB & SA & 8.10 & \underline{6.66}$^{*}$ & 0.21 & 5.97 & \underline{5.88} & 0.90 & \underline{9.86} & 10.56 & 0.58 \\
NGB & SA & 9.84 & \underline{7.80}$^{*}$ & 0.11 & 7.48 & \underline{6.30} & 0.38 & \underline{11.10} & 12.24 & 0.43 \\
GPR & SA & 6.90 & \underline{6.31} & 0.75 & \underline{4.87} & 4.87 & 1.00 & 8.72 & \underline{8.61} & 0.82 \\
\midrule
ET & Hybrid & \underline{6.98} & 7.04 & 0.94 & 6.09 & \underline{5.84} & 0.88 & 8.15 & \underline{8.10} & 0.97 \\
CB & Hybrid & 6.94 & \underline{6.48} & 0.93 & \underline{5.44} & 5.56 & 0.95 & \underline{8.63} & 10.10 & 0.28 \\
NGB & Hybrid & 7.44 & \underline{6.63} & 0.61 & 5.86 & \underline{5.36} & 0.91 & \underline{8.60} & 9.15 & 0.88 \\
GPR & Hybrid & 7.04 & \underline{6.30} & 0.59 & \underline{4.75} & 4.99 & 1.00 & \underline{8.15} & 8.21 & 0.93 \\
\midrule
\multicolumn{2}{l}{best of 8 (nested)} & 6.86 & \underline{6.28} & 0.79 & \underline{4.91} & 4.94 & 1.00 & 8.67 & \underline{8.48} & 0.73 \\
\bottomrule

%% file: sec_results.tex
\label{sec:e1}%
Before the two strategies are compared, we look at the way of evaluating them. Evaluated jointly over all materials, as for example in \citet{Akbari2022MeltpoolNet}, the eight pooled configurations reach a MAPE of 6.5 to 10.3\,\% and an $R^2$ of 0.940 to 0.971 with full data. On the ceramic alone, the same predictions reach 8.1 to 13.1\,\% and an $R^2$ of 0.881 to 0.928. The joint view also hides the direction of the differences. Jointly, the pooled model has the lower error in seven of the eight configurations, whereas on the ceramic alone the single-task model is better in six of eight. The largest loss on the ceramic, 1.48\,pp for CB in hybrid mode, shrinks to 0.36\,pp in the joint view, because the two metals dominate the average. One metric over all tasks can thus reverse the comparison, which is why the protocol of \cref{sec:method} evaluates per material.

\begin{figure}[t]
  \centering
  \includegraphics[width=0.95\textwidth]{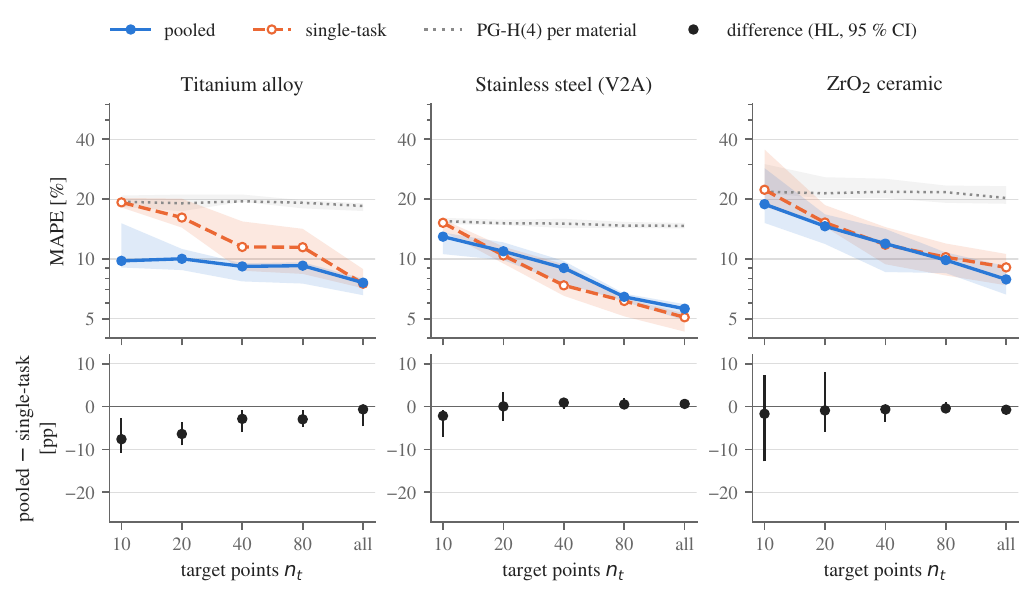}
  \caption{Few target data: depth MAPE with $n_t$ target points for the single-task and the pooled model, each with its selected configuration, and for PG-H(4) alone, fitted on the same points. Top: median and interquartile range over ten repetitions, log scale. Bottom: paired difference pooled minus single-task, Hodges-Lehmann estimate with 95\,\% CI.}
  \label{fig:e2}
\end{figure}

\begin{table}[t]
\caption{Ten target points: paired MAPE differences over ten repetitions in pp, Hodges-Lehmann estimate and 95\,\% CI. \emph{Selected}: lowest inner cross-validation error. $^{a}$GPR on $(\log p,\log\dot m,\log v)$ of one other material, recalibrated on the target points by an offset or an affine map; source and map are chosen by leave-one-out on these points. $^{b}$GPR on the same inputs on the residual of PG-H(4) per material, without tuning.}
\label{tab:e2}
\centering\footnotesize%
\begin{tabular}{lccc}
\toprule
 & Titanium & Stainless steel & \ZrO{} \\
\midrule
\input{table3}\end{tabular}
\end{table}

With a full dataset for every material, we expected pooling to cost no accuracy, and \cref{tab:e1} shows no significant loss, in line with the first expectation of \cref{tab:expectations}. In the nested selection, shown in the last row, the pooled model chooses GPR in every split. The difference between pooled and single-task model is $-0.58$\,pp on the titanium alloy with a CI of $[-1.62,0.45]$, $+0.03$\,pp on the steel with $[-0.62,0.68]$ and $-0.19$\,pp on the ceramic with $[-1.96,1.58]$. None of them is significant. On the steel, the two strategies are practically equivalent ($P_\text{ROPE}=1.00$). On the titanium alloy and the ceramic, the pooled model is slightly ahead, and the evidence for equivalence within the narrow margin of $\pm1$\,pp is undecided ($P_\text{ROPE}=0.79$ and $0.73$). Among the individual configurations, no significant difference favours the single-task model on any material, including the ceramic, whose shape differs from that of the metals.

\label{sec:e2}%
We now turn to a target material with only a few experiments. Here we expected the largest gain for a material that is similar to another one, and \cref{fig:e2,tab:e2} show it. With ten target experiments, the selected single-task models are not significantly more accurate than the physics backbone fitted to the same experiments. Ten points are too few for these learners on their own. The selected pooled model, which is a GPR in every repetition, halves the median error on the titanium alloy from 19.3 to 9.8\,\%. The paired difference is $-7.6$\,pp with a CI of $[-10.8,-2.6]$. With twenty experiments the error falls from 16.2 to 10.0\,\%, and this difference is significant after Holm's correction ($p=0.012$). At ten experiments the Holm-corrected test narrowly misses the 5\,\% level ($p=0.068$). As a check on the overlap of the repetitions, the corrected resampled $t$-test gives $p=0.033$ at ten and $p=0.006$ at twenty experiments. On the steel, the pooled model lowers the error from 15.2 to 13.0\,\% at ten experiments, which is significant only without correction. On the ceramic, the difference of $-1.7$\,pp is not significant. With more target data, the advantage on the titanium alloy remains up to eighty experiments, where it is still $-3.0$\,pp with a CI of $[-4.8,-0.9]$. On the steel it disappears from twenty experiments on, and with all target data all differences are within 0.8\,pp.

\begin{figure}[t]
  \centering
  \includegraphics[width=\textwidth]{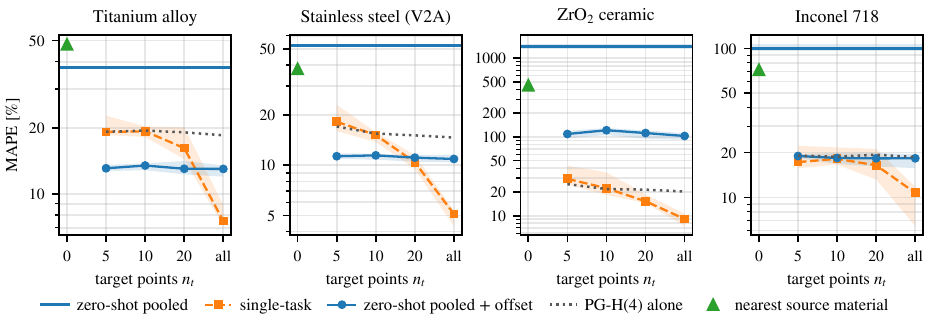}
  \caption{Held-out material: depth MAPE on the held-out material over ten test sets, log scale. Zero-shot pooled ($k$-fold selection): trained on the three other materials, median and interquartile range. Single-task and zero-shot pooled model with an offset from $n_t$ target points: median and interquartile range. PG-H(4) alone on the $n_t$ points and the unchanged GPR of the nearest source material: median.}
  \label{fig:e3}
\end{figure}

\begin{table}[t]
\caption{Held-out material: errors on the held-out material. MAPE (\%) is the median over ten test sets of 25\,\% of the target points. Zero-shot: pooled model trained on the three other materials, with the configuration selected on them by pooled $k$-fold cross-validation or by leaving out one source material (LOSO). Nearest: GPR of the source material nearest in $(E,H)$, unchanged. Depth factor and shape error of the $k$-fold selection on all target points: geometric mean of predicted to measured depth, and MAPE after removing the mean log bias. Offset: zero-shot model with one log-scale offset from five target points.}
\label{tab:e3}
\centering\footnotesize
\setlength{\tabcolsep}{3.2pt}
\begin{tabular}{@{}lrrrrrrrrrrr@{}}
\toprule
 & \multicolumn{5}{c}{Zero-shot ($n_t=0$)} & \multicolumn{3}{c}{Single-task} & PG-H(4) & \multicolumn{2}{c}{Offset, $n_t{=}5$} \\
\cmidrule(lr){2-6}\cmidrule(lr){7-9}\cmidrule(lr){10-10}\cmidrule(l){11-12}
Target & $k$-fold & LOSO & nearest & depth factor & shape err. & $n_t{=}5$ & $n_t{=}10$ & all & $n_t{=}5$ & $k$-fold & LOSO \\
\midrule
Titanium        & 37.6   & 38.0  & 48.0  & 0.62 & 11.9  & 19.1 & 19.3 & 7.5  & 19.2 & 13.1  & 13.7 \\
Stainless steel & 52.4   & 22.8  & 38.0  & 1.49 & 10.6  & 18.3 & 15.2 & 5.1  & 17.1 & 11.3  & 14.3 \\
\ZrO{}          & 1418.7 & 438.5 & 452.2 & 9.92 & 105.1 & 29.4 & 22.3 & 9.1  & 25.1 & 108.9 & 28.7 \\
Inconel 718     & 100.3  & 82.7  & 71.8  & 2.00 & 17.2  & 17.3 & 18.1 & 10.7 & 19.1 & 18.9  & 23.7 \\
\bottomrule
\end{tabular}
\end{table}

\label{sec:ablation}%
According to \cref{sec:design}, this gain should come from the relation between the tasks that the encoding offers to the learner, and not from pooling as such. To test this, we replaced $E$ and $H$ by two identifiers. In the first one, the ceramic is the reference and each metal has one indicator column, so the two similar metals differ in both columns and are the pair that is farthest apart. With this encoding the pooled model becomes worse, by 3.9\,pp with a CI of $[1.8,6.8]$ on the titanium alloy at twenty experiments and by 2.7\,pp with $[1.0,6.3]$ on the steel at ten, and it no longer differs significantly from the single-task models on any material. On the titanium alloy at ten experiments, its median error is 17.2\,\%, close to the 19.3\,\% of the single-task model. In the second identifier, every material has its own indicator column, so the learner is free to treat the two metals as similar. With this encoding the Gaussian process learns the similarity of the two metals from the responses, and the pooled model keeps the gain on the titanium alloy. With 9.4\,\% at ten experiments, it is 7.4\,pp better than with the first identifier, with a CI of $[3.9,10.6]$ and in all ten repetitions. With the same learner and the same data, the result thus ranges from no gain to a halved error, depending on the encoding of the tasks. In an unpenalised linear model the two identifiers are equivalent. For a learner that works with distances they are not, and reference coding places the similar tasks far apart and costs the gain, as argued in \cref{sec:design} for an arbitrary assignment. Of the three encodings, only the descriptors have a position for a new task.

What does come close to the pooled model at ten experiments is a GPR of the other metal that is recalibrated on the target points (\cref{tab:e2}). It does not differ significantly from the pooled model. This is what the split into shape and level predicts. With ten points, the pooled model takes the shape from the similar material and needs the target points mainly for the level, and a recalibrated model of the similar material does the same.

The effect of pooling also depends on the learner, which has to keep the differences that remain between the tasks. The tree ensembles in standalone mode gain most. As single-task models they reach 30 to 36\,\% on the metals at ten experiments, and as pooled models 11 to 17\,\%. On the ceramic, in contrast, three of the eight configurations lose significantly through pooling at ten experiments, namely ET and NGB in standalone mode and CB in hybrid mode with 72, 19 and 11\,pp, while GPR in standalone mode gains 22\,pp. Apparently, a learner that cannot keep the ceramic apart from the metals takes over a shape that does not fit. A metric over all materials would average these losses with the gains on the metals, which is a second reason to evaluate per task. The nested selection avoids these configurations, since it chooses GPR almost always. A stronger pooled learner brings the gain to the steel as well, the second of the two similar materials. The pre-trained TabPFN~\cite{Hollmann2025}, used in its later release 2.5 without tuning, is not better than the selected single-task models when it is trained per material. Pooled with $E$ and $H$, it reaches 8.8\,\% on the steel at ten experiments, compared with 15.2\,\% for the single-task model, and is 2.6\,pp better than our selected pooled model in the paired comparison. Pooling also improves the coverage of the prediction intervals of the GPR. With ten target experiments, the nominal 90\,\% prediction intervals of the pooled models cover 88 to 97\,\% of the test points, and those of the single-task models only 41 to 64\,\%.

The gain holds up in further checks. It is not due to a noisy selection of the single-task models with only ten points, since on the metals the pooled model is also better than a simple single-task GPR without tuning and selection, as \cref{tab:e2} shows. It does not depend on the input sets either. If the single-task models receive the process features $\psi(x)$ of the pooled model, the pooled model remains better on the metals at ten experiments, by 7.0\,pp on the titanium alloy and 3.0\,pp on the steel. The most important check concerns the grid, which the three materials share, so that the pooled model sees the other materials at nearly all settings of the target test set. We therefore removed these points from its training data. The paired change of the pooled model is at most 2.1\,pp. On the titanium alloy it remains better than the single-task models from ten to forty experiments, at ten by 9.3\,pp with a CI of $[-12.0,-5.8]$. On the steel the difference is then no longer significant.

\begin{figure}[t]
  \centering
  \includegraphics[width=0.5\textwidth]{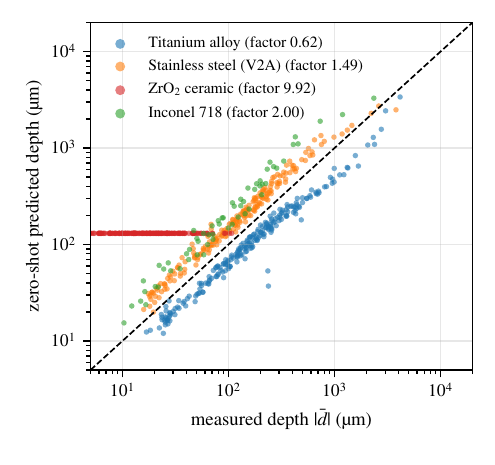}
  \caption{Zero-shot pooled prediction, selected by $k$-fold cross-validation, against measured depth for all target points, log scale, with the identity dashed. Bands parallel to the identity indicate a right shape at a wrong level; the legend gives the depth factor.}
  \label{fig:e3shape}
\end{figure}

\label{sec:e3}%
A material without any experiment is a case for the pooled model alone, since a single-task model has nothing to learn from. The pooled model predicts it from its descriptors, and the question is how far this prediction can be trusted. According to \cref{tab:expectations}, the similar tasks should supply the shape of the response. The level depends on where the new task lies among them, and this should remain open, since each zero-shot model has three source materials and two descriptors and is thus at the counting limit. In MAPE, the zero-shot models are far off, with a median of 38 to 100\,\% on the metals and above 1000\,\% on the ceramic, as \cref{tab:e3,fig:e3} show. However, on the metals this error is mainly an error in the level. \Cref{fig:e3shape} plots the predicted against the measured depth. For the metals, the points form narrow bands parallel to the identity, so the dependence on the process parameters is right, and the whole response is shifted by a factor. This factor is 0.62 for the titanium alloy, 1.49 for the steel and 2.00 for Inconel~718. If it is removed in hindsight, the remaining error of the zero-shot models is 11.9, 10.6 and 17.2\,\% on the three metals. For comparison, the physics model PG-H(4) fitted to the full training data of the target material itself reaches 18.5, 14.7 and 18.7\,\%. The offset from five target points, reported below, shows the transfer of the shape without hindsight.

The error in the level is consistent with the counting limit and is not a weakness of one learner. Among the source metals, the harder titanium alloy is milled more deeply than the softer steel. The models extend this relation to Inconel~718, which is harder still and in fact is milled less deeply than both. Three source materials cannot show that the relation does not continue. Every configuration misses the level in the same direction on the titanium alloy and on Inconel~718, with factors of 0.28 to 0.66 and 1.49 to 2.00. Without $E$ and $H$, the model predicts roughly the geometric mean depth of its sources, which is far too shallow for the titanium alloy and the steel, with factors of 0.30 and 0.39, and matches Inconel~718 only by chance with 0.85. On the ceramic, whose hardness of 1225\,HV lies far outside the range of the sources, the GPR in standalone mode falls back to its prior mean and predicts a constant depth. Here neither level nor shape transfers, as one would expect for a task that is not similar to the others.

Two practical consequences follow. The first one concerns the protocol. Cross-validation over the pooled source data chose the configuration that transfers worst on three of the four materials, so it carries little information about transfer. A selection for transfer has to leave out a task. Leaving out one source material at a time lowers the zero-shot error on the steel from 52.4 to 22.8\,\% and on Inconel~718 from 100.3 to 82.7\,\%. The second one concerns the uncertainty. The 90\,\% prediction intervals of the zero-shot GPR cover only 3 and 5\,\% of the target points on the titanium alloy and on Inconel~718, so they do not warn of the wrong level. Without target data, even the GPR of the nearest source material, applied unchanged, is better than the zero-shot pooled model on three of the four materials. The level of a new task should therefore be measured.

Since on the metals mainly the level is wrong, a few target experiments are enough to correct it. One offset on the log scale, estimated on five target points, reduces the error of the zero-shot model to 13.1\,\% on the titanium alloy and to 11.3\,\% on the steel. A single-task model trained on the same five points reaches 19.1 and 18.3\,\%, and PG-H(4) fitted on them 19.2 and 17.1\,\%. The paired differences to the single-task model are $-7.2$\,pp with a CI of $[-10.4,-5.4]$ and $-7.5$\,pp with $[-30.8,-3.7]$. For Inconel~718, the offset model and the single-task model are on a par with 18.9 and 17.3\,\%. On the ceramic, an offset cannot repair a constant prediction. The offset does not improve with more target points, since it corrects only the level, so further points are better added to the pooled training data. For Inconel~718, this lowers the error to 11.8\,\% at twenty experiments, which is 4.6\,pp below the single-task model, with a CI of $[-17.2,-1.6]$.

%% file: table3.tex
single-task $-$ PG-H(4) per material & $-0.5$ $[-1.9,1.1]$ & $-0.8$ $[-2.5,0.7]$ & $-1.2$ $[-3.4,17.9]$ \\
pooled $-$ PG-H(4) per material & $-7.9$ $[-10.9,-3.4]$ & $-3.3$ $[-6.7,-1.8]$ & $-2.4$ $[-6.5,7.0]$ \\
pooled $-$ single-task, selected & $-7.6$ $[-10.8,-2.6]$ & $-2.2$ $[-7.0,-0.7]$ & $-1.7$ $[-12.8,7.5]$ \\
pooled $-$ single-task, simple GPR$^{b}$ & $-7.8$ $[-11.9,-3.6]$ & $-5.1$ $[-9.6,-2.3]$ & $+1.1$ $[-4.1,8.7]$ \\
pooled $-$ transfer, recalibrated$^{a}$ & $+0.2$ $[-2.5,6.6]$ & $-1.5$ $[-3.6,0.7]$ & $-16.8$ $[-18.4,0.6]$ \\
\bottomrule

%% file: sec_discussion.tex
The experiments agree with what is known about pooling from forecasting and multilevel statistics. Pooling stabilises a model where data are scarce~\cite{MonteroManso2021}, and complete pooling suppresses real differences between groups~\cite{GelmanHill2007}. The design of \cref{sec:design} decides how the two balance. Descriptors let the learner use a similar task, and a learner that uses the distances between the tasks can keep a dissimilar one apart, as the Gaussian process did for the ceramic with few target data. The choice of the learner and a nested selection of the configuration are therefore part of the design. For a new task, the counting limit applies to every learner that can represent an affine dependence on the descriptors, and a single held-out task cannot validate a set of descriptors.

The data come from one process on one machine and comprise four materials, of which only the ceramic differs in its shape, so what we observed for a dissimilar task rests on a single case. We compared complete pooling with single-task models and with a simple recalibrated transfer. Hierarchical models with partial pooling~\cite{GelmanHill2007} and multi-task Gaussian processes~\cite{Bonilla2008} were not part of the comparison, so our results do not rank pooling among these alternatives. Since the nested selection almost always chooses the Gaussian process for the pooled model, the conclusions concern mainly this learner.

Whether one pooled model can replace many single-task models is determined to a large extent by its design. We derived which conditions the inputs and the encoding of the tasks have to fulfil, and showed with the counting limit that $K$ tasks with $d$ descriptors in general position cannot test even an affine dependence of the level on the descriptors as long as $K\le d+1$. The split of the response into shape and level turned this into expectations for a target task with full, few and no data, and the experiments in abrasive waterjet milling supported them. Evaluated per task with a nested selection, pooling cost no significant accuracy with full data. With ten experiments on a material that has a similar one among the sources, it halved the median error from 19.3 to 9.8\,\%, whereas the same model with a reference-coded identifier gained nothing. For a held-out metal it transferred the shape of the response, and an offset from five experiments reached 13.1\,\% on the titanium alloy, where a single-task model reached 19.1\,\%. One metric over all tasks would have hidden where pooling helps and where it does not.

Future work will extend the number of source materials, which is needed to learn the level from the descriptors, and compare complete pooling with partial pooling. For practice, we recommend describing the tasks by a few measured properties that are comparable across all tasks, evaluating a pooled model per task and against a physics model fitted to the target data, and planning a few experiments for the level of every new task.